\documentclass[runningheads]{llncs}
\usepackage[T1]{fontenc}
\usepackage{graphicx}
\usepackage{xcolor}
\usepackage{kotex}
\usepackage{siunitx}

\begin{document}

\title{A Portable Data Collection System with Human Gaze toward Coarse-to-Fine Imitation Learning}
    
\titlerunning{Portable Data Collection System with Human
Gaze}
\author{
Joonwoo Hur\inst{1} \and
Linan Deng\inst{1} \and
Jiung Yang\inst{1} \and
Nayoung Oh\inst{1} \and
Kyunggeune Oh\inst{2} \and
Daehyung Park\inst{1}$^{*}$
}
\authorrunning{J. Hur et al.}
\institute{Korea Advanced Institute of Science and Technology, Yuseong-gu Daehak-ro 291, Daejeon 34141, South Korea
\and
Department of Mechanical and Measurement \& Control Engineering,
Idaho State University, Pocatello, ID 83209, USA
}

\maketitle
\pagestyle{empty}
\def\thefootnote{*}\footnotetext{Corresponding author: \email{daehyung@kaist.ac.kr}}\def\thefootnote{\arabic{footnote}}

\begin{abstract}
We address the problem of collecting multi-granularity demonstrations for coarse-to-fine imitation learning in robotic manipulation. Such demonstrations require global scene context for coarse-level decision-making and local visual cues for fine-grained manipulation, where human gaze provides direct attention to task-relevant regions. However, current portable interfaces struggle to jointly capture visual observations, human gaze, and accurate gripper actions without relying on external tracking hardware. To overcome these limitations, we introduce a portable data-collection system comprising a handheld gripper with onboard localization and gaze-tracking glasses. We further design a controller mount to minimize mechanical play between the tracking controller and gripper, along with an adaptive fingertip to improve grasp stability during demonstrations. The system synchronously records the griper's 6-degree-of-freedom (DoF) pose and 1-DoF opening angle, the operator's 6-DoF head pose and gaze direction, and RGB video streams from wrist- and head-mounted cameras at approximately \qty{30}{\hertz}. We demonstrate that the system captures synchronized multimodal demonstrations across manipulation phases, from coarse object transport to fine-grained execution, enabling multi-granularity supervision for coarse-to-fine imitation learning. 

\end{abstract}
\section{Introduction}
Imitation learning (IL) has enabled robots to efficiently learn diverse and agile manipulation skills~\cite{jang2023inverse}, and the performance of the learned policy hinges on the quality and quantity of demonstration data. Manipulation tasks such as clamp passing and assembly require diverse granularities of visual detail and motion precision. For varying visual details, space-grounding methods localize the regions referred to by instructions~\cite{kim2024lingo}, and C2F-Space~\cite{oh2025c2f} progressively refines vision-language model (VLM)-estimated coarse regions to align with precise local environments. For motion precision, DiSPo~\cite{oh2024dispo} leverages a diffusion-based state space model to generate multi-scale actions from diverse coarse demonstrations. Collecting gaze along with scene observation and gripper motion is able to link the operator's visual focus to the corresponding actions, providing multi-granularity supervision for coarse-to-fine learning~\cite{lee2026act,zuo2026gaze2act}.

Recent manipulation interfaces have made data collection more portable and scalable. However, these interfaces treat gripper pose estimation and gaze capture as separate problems, leaving portable, synchronized integration of these heterogeneous signals unexplored.

To fill this gap, we design a portable data collection pipeline that captures precise gripper poses via onboard SLAM, together with operator gaze, requiring no additional tracking devices. In addition, we redesign the gripper with an adjustable structure and an adaptive fingertip, so that pose error is dominated by the controller's measurement precision rather than gripper slack, and grasp stability is improved. Building on this hardware, we align all sensing streams in space and time, so that the resulting gripper motion and gaze together can provide multi-granularity supervision for coarse-to-fine imitation learning.

\section{Related Work}

\subsection{Portable Manipulation Interfaces}
Manipulation demonstrations are typically collected via leader-follower teleoperation, kinesthetic teaching, and human-centric sources. Leader-follower teleoperation~\cite{Zhao-RSS-23,gello} maps the operator's motion to the robot through direct joint-space synchronization, and produces accurate, directly executable trajectories for policy learning. Kinesthetic teaching~\cite{argall-ras09,billard-handbook08} instead lets the operator hold the robot itself and guide it through the task, which removes the mapping between two separate devices and makes the operation intuitive. However, both require a physical robot at every collection station. Kinesthetic teaching further limits a single operator to guiding one arm at a time, making bimanual demonstrations difficult to collect. Human-centric sources such as egocentric video~\cite{ego4d} scale more easily, but the embodiment gap between a human hand and a robot gripper makes these observations hard to translate into robot actions directly.

Handheld interfaces collect demonstrations without a robot. The operator holds the same end-effector that the robot carries, so the recorded gripper poses transfer directly to the robot. Trajectory optimization then converts these poses into joint motions of the robot~\cite{yoon2023learning} while avoiding collisions with the environment~\cite{kim2022graphdistnet}. UMI~\cite{chi2024umi} estimates the gripper pose through SLAM from a wrist camera and an inertial measurement unit (IMU). YUBI~\cite{ohkawa2026yubi} instead estimates the pose through a virtual reality (VR) system, and its finger-aligned jaws enable the operator to apply force precisely. Other handheld or wearable systems pursue the same goal through different hardware, including low-cost exoskeletons~\cite{airexo}, augmented reality (AR)-assisted capture~\cite{arcap}, and haptic gloves~\cite{zhang-rss25}.

Despite this progress, these interfaces either recover the gripper pose offline or rely on external tracking hardware. UMI recovers the pose after the demonstration ends~\cite{orb-slam3}, and YUBI depends on a headset that a separate rig carries. We therefore design a data collection gripper that estimates its own pose through onboard SLAM.

\subsection{Coarse-to-Fine Data Collection}

Coarse-to-fine manipulation applies fine control at the segments that decide task success and coarse motion across the rest~\cite{coarse2021johns,oh2024dispo}. A policy that exploits this structure needs demonstrations that mark which segments matter. Recent work obtains such marks through tactile sensing. A visuo-tactile collection system~\cite{kim2026visuotactile} records contact geometry together with images and produces multimodal datasets designed for coarse-to-fine learning algorithms. However, these systems ignore where the operator looks while performing the task. Gaze carries that information, since the operator fixates the object that the task acts on~\cite{pelz-ebr01}. Prior work has explored gaze by linking the operator's fixations to action resolution during operation~\cite{lee2026act,zuo2026gaze2act}. We build on this direction by integrating gaze tracking into the handheld data collection system that records gaze as fine-grained, task-relevant visual cues.

\begin{figure}[t]
\centering
\includegraphics[width=\textwidth]{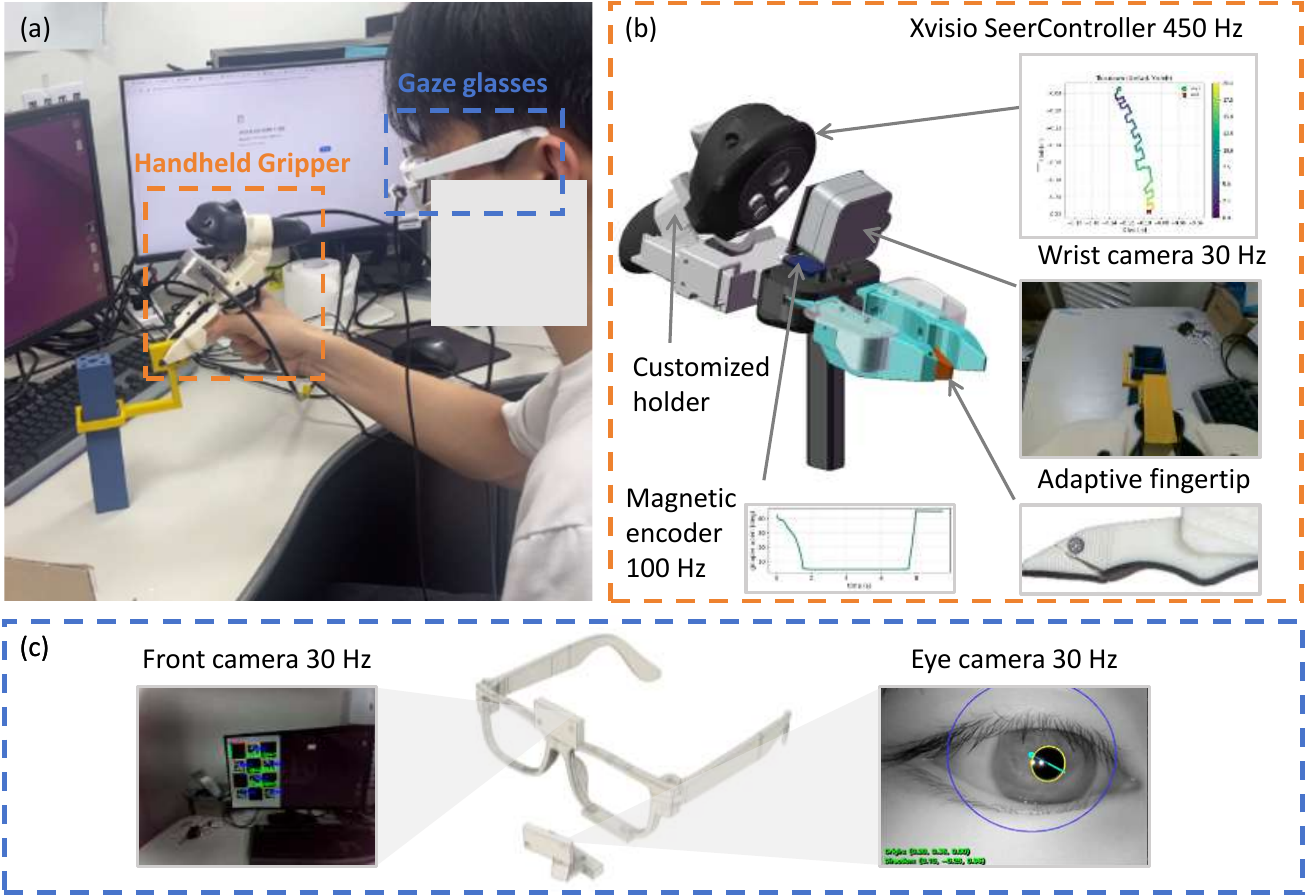}
\caption{Overview of our data collection system. (a) The operator uses the system to collect data in a typical coarse-to-fine task, clamp passing. (b) Handheld gripper. (c) Gaze glasses.}
\label{fig:system_overview}
\end{figure}

\section{Proposed System}

We propose a data collection system that captures precise demonstrations for coarse-to-fine imitation learning. The overview of the system is shown in Fig.~\ref{fig:system_overview}. Building on YUBI~\cite{ohkawa2026yubi}, our system introduces three improvements: (i) tracking the gripper pose using onboard SLAM without a headset, (ii) redesigning the gripper to reduce errors caused by mechanical play in the controller mount and jaws, and (iii) integrating a glasses module that records head pose and gaze in a common coordinate frame.

\subsection{Hardware Design}
The overall system consists of two handheld grippers and a pair of glasses. An example setup for a single-handed task, using one gripper and the glasses, is illustrated in Fig. 1(a). The hardware design is detailed as follows.

\textbf{Gripper with Adaptive Fingertip.}
Each gripper features a two-finger design that enables the operator to directly guide the grasping motion during the task, thereby accelerating data collection. We mount an Xvisio SeerController on each gripper. We redesign the controller holder to fit the controller securely and use screws to maintain a consistent controller pose relative to the gripper across sessions. We further design an adaptive fingertip to increase the contact area, thus enhancing the grasp stability when grasping slender objects in different orientations.

\textbf{Sensing on the Gripper.}
The SeerController estimates the pose of each gripper through onboard SLAM, so gripper poses are available in real time without a headset or offline reconstruction. We calibrate the two controllers with a ChArUco board to record the poses of both grippers in a single coordinate frame. For the wrist camera, we design a bracket and mount a RealSense D405 above each gripper. Following YUBI, we use a magnetic encoder to measure the angle of the gripper jaws.

\textbf{Glasses.} The glasses carry two cameras, a front camera and an eye camera. The front camera captures the scene that the operator sees, and we project the gaze point onto this image. We track the pose of the glasses through solvePnP with the same ChArUco board used for the controller calibration. Thus the pose of the glasses and the poses of grippers share a single coordinate origin. The eye camera observes the operator's eye. We detect the pupil in each frame and estimate the eyeball center using an open-source eye tracker~\cite{orlosky2024eyetracker}, which thresholds the darkest region of the eye image and fits an ellipse to the pupil contour. The gaze direction is the ray from the eyeball center through the pupil, and we map it to a pixel in the front image with a second-order polynomial. We calibrate both the eyeball center and the polynomial once before data collection: the eyeball center from pupil ellipses observed while the operator looks in various directions, and the polynomial from the operator fixating a grid of on-screen targets.

\begin{figure}[t]
\centering
\includegraphics[width=\textwidth]{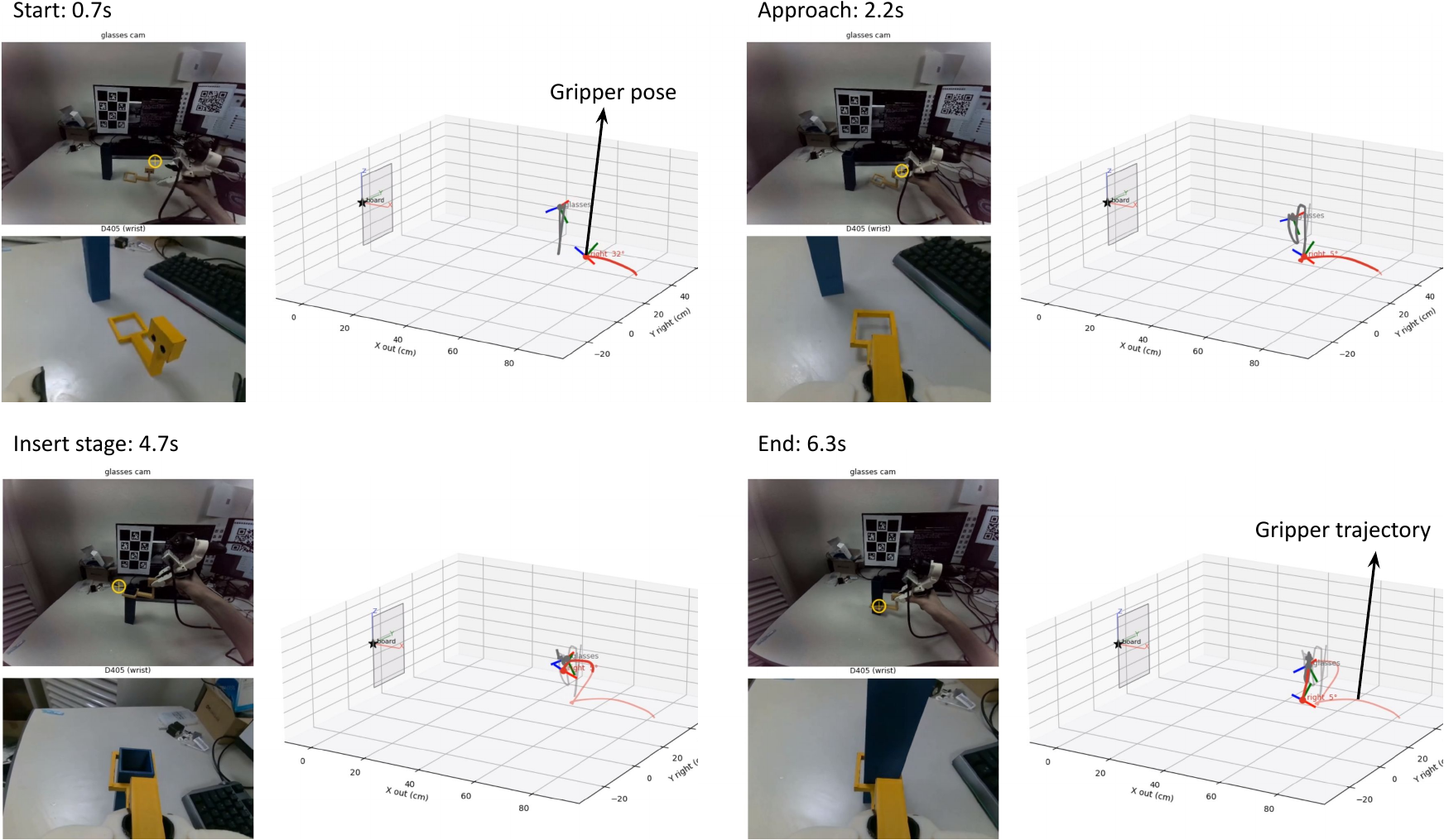}
\caption{A single demonstration of the clamp-passing task collected with our system, shown at four time steps (start, approach, insertion, and end). The yellow circle marks the estimated gaze point in the front camera image, with a fixed radius of 16\,px (1/40 of the image width) for visibility.}
\label{fig:data_rep}
\end{figure}

\subsection{Data Collection and Processing}
We publish each sensing channel as a separate ROS~2 topic: gripper pose ($\times$2), gripper jaw angle ($\times$2), wrist camera ($\times$2), head-mounted front camera, and gaze. Pose and jaw angle topics are recorded into ROS 2 bag files, while the wrist camera stream is encoded directly to video. Gripper pose is recorded at $\sim$\qty{450}{\hertz}, jaw angle at \qty{100}{\hertz}, and the two cameras and gaze at $\sim$\qty{30}{\hertz}. A single-demonstration summary of the clamp-passing task collected with our system is shown in Fig.~\ref{fig:data_rep}.

We timestamp each message by its arrival time at the host PC, not by the timestamp the controller itself reports. The two controllers run on separate internal clocks that are not synchronized with each other or with the host, so using their own timestamps would let the two grippers' recorded trajectories drift apart over a session. Recording arrival time on the host PC keeps every channel on the same clock. 

Raw controller pose is reported in each controller's own axis convention, internal to its SDK. We re-express it in a shared convention that also matches the board's own axes, using a fixed axis-relabeling rotation. Each controller runs its own onboard SLAM and starts tracking at an arbitrary origin, unrelated to the workspace or to the other controller. We anchor both to a calibration board fixed in place within the workspace: each controller in turn locks its onboard detector onto one marker on the board and reports that marker's pose in its own SLAM frame; we average these observations and invert the result into a transform from that controller's origin to the board. Gripper pose is produced in real time by each controller's own onboard SLAM as it moves, so no separate step is needed afterward to reconstruct it from video. Head pose is computed afterward by detecting the calibration board in the saved frames. The head-mounted camera separately estimates its own pose relative to the same board on every frame by detecting it directly in each image, rather than propagating an estimate from the previous frame, so its readings carry no accumulated drift. The board's markers use the AprilTag format. Composing these transforms places gripper pose, head pose, and gaze in one common, board-anchored frame for every session.

\subsection{Data Representation}
We express all spatial quantities in the shared board-anchored frame defined in §3.2. Gripper pose and head pose are each recorded as a timestamp with a 3D position and a quaternion orientation. Gripper jaw angle is recorded as a timestamp with a continuous angle ranging from fully closed to fully open. We also record video from a head-mounted front camera, but only the wrist camera is used to train a robot policy (e.g., for a UR5 or Franka arm). A head-mounted viewpoint has no equivalent on such an arm since there is no head to mount a camera on. The policy would never see that view at deployment. The robot policy's input is a centered square crop of the wrist camera frame.
\section{Conclusion}
We present a portable, robot-free system for collecting bimanual manipulation demonstrations, combining real-time onboard gripper pose, gripper joint angle, and operator gaze in one shared world frame, without external tracking devices. We also redesign the gripper mechanism to reduce mechanical play, so that pose error is dominated by the controller's own measurement precision and fabrication precision rather than slack in the gripper. We pair gripper motion with gaze, so that gaze can potentially serve as a signal for distinguishing coarse reaching motion from the fine, contact-driven part of a task. We believe this makes the system a useful tool for collecting the kind of demonstration data that gaze-conditioned, coarse-to-fine manipulation policies need. A limitation of this work is that the calibration board must remain visible to the head-mounted camera for head-pose estimation. Occluding the board can make the estimate unreliable, as in robot navigation, where sensor occlusion reduces visibility and increases uncertainty~\cite{ryu2022confidence}. In future work, we will quantitatively evaluate pose and gaze accuracy, and analyze how gaze behavior differs between coarse and fine phases across multiple demonstrations.

\subsubsection*{Acknowledgements.}
This research was supported by the IITP (Institute of Information \& Communications Technology Planning \& Evaluation)-ITRC (Information Technology Research Center) grant funded by the Korea government (Ministry of Science and ICT, MSIT) (IITP-2026-2024-00437102), the Institute of Information \& communications Technology Planning \& Evaluation(IITP) grant funded by the Korea government(MSIT) (No. RS-2024-00336738, Development of Complex Task Planning Technologies for Autonomous Agents), the National Research Foundation of Korea(NRF) grant funded by the Korea government(MSIT) (No. RS-2026-25482412), Artificial intelligence industrial convergence cluster development project funded by the MSIT \& Gwangju Metropolitan City, and the KAIST Institute's own research project.

\subsubsection*{Disclosure of Interests.}
The authors have no competing interests to declare that are relevant to the content of this article.

\bibliographystyle{splncs04}
\bibliography{references}

\end{document}